\documentclass[conference]{IEEEtran}

\usepackage{cite}
\usepackage{amsmath,amssymb,amsfonts}
\usepackage{algorithmic}
\usepackage{enumitem}
\usepackage{graphicx}
\usepackage{xcolor}
\usepackage{comment}
\usepackage{placeins}
\usepackage{listings}
\usepackage{booktabs}
\usepackage{multirow}

\usepackage{soul}

\lstdefinelanguage{MLIR}{
  keywords={func, return, ins, outs, dense},
  keywordstyle=\color{blue}\bfseries,
  keywords=[2]{linalg, arith, tensor},
  keywordstyle=[2]\color{teal}\bfseries,
  comment=[l]{//},
  commentstyle=\color{gray}\itshape,
  basicstyle=\ttfamily\footnotesize,
  breaklines=true,
  frame=single,
  numbers=left,
  numberstyle=\tiny\color{gray},
  showstringspaces=false
}

\usepackage{tikz}
\usetikzlibrary{positioning, arrows.meta, fit}

\begin{document}

\title{Multi-Agent Reinforcement Learning for \\MLIR Compiler Optimization\vspace{-0.4cm}}

\author{
\IEEEauthorblockN{Prakanth Thilakaraj}
\IEEEauthorblockA{\textit{Department of Computer Science} \\
\textit{University of Warwick, UK}\\
{\small Prakanth.Thilakaraj@warwick.ac.uk}}
\and
\IEEEauthorblockN{Gihan R. Mudalige}
\IEEEauthorblockA{\textit{Department of Computer Science} \\
\textit{University of Warwick, UK}\\
{\small g.mudalige@warwick.ac.uk}}\vspace{-0.6cm}
}

\newcommand{\name}{MARLIR}

\maketitle

\begin{abstract}
Machine learning-guided compiler optimization has gained increasing attention as an alternative to manually designed heuristics for exploring larger and hardware-dependent optimization spaces. While reinforcement learning (RL) has been explored for individual compiler optimization problems, existing approaches largely formulate optimization decisions independently or within a single optimization space.
In this paper, we introduce \name, a new cooperative multi-agent reinforcement learning (MARL) formulation of compiler auto-tuning for MLIR-based compiler pipelines. \name{} represents the compiler intermediate representation as a graph that captures control-flow and data-flow and uses a GNN to extract its features, which is then used by reinforcement learning agents to predict compiler optimization configurations. Different agent \textit{policies}  can be used for different classes of optimization problems, while a shared critic uses information from the wider program to guide training. The predicted configurations are applied through the compiler's existing transformation mechanisms and then compiled and executed. The measured execution time then directs the reward for training agents. The formulation supports multiple sequential optimization levels, specifically targeting MLIR's lowering pipeline. \name~is instantiated in the IREE compiler for tile-configuration prediction of contraction and convolution operations. Separate policies predict structure of the tiles for these operation classes, which are then materialized as IREE transform-dialect tuning specifications. Evaluation on machine-learning workloads including AlexNet, VGG16, and ResNet18 demonstrates an end-to-end runtime improvement of up to $2.05\times$ and $1.82\times$ over IREE's baseline compiler configuration on CPUs and GPUs.

\end{abstract}

\begin{IEEEkeywords}
MLIR, Compiler Optimization, Reinforcement Learning, Cost Model
\end{IEEEkeywords}

\vspace{-0.3cm}
\section{Introduction}


\noindent Rapid advancements in machine learning have led to increasingly complex models that must execute efficiently across a wide range of hardware, including CPUs, GPUs and specialized accelerators. Compilers play a critical role in translating these models into efficient target-specific code. However, modern compiler pipelines expose a large number of optimization choices, including transformation strategies, tuning parameters and hardware-specific configurations. The effectiveness of these choices often depends on both the structure of the program and the target architecture, resulting in large and highly interdependent optimization spaces. Traditionally, compiler developers address this problem using manually designed heuristics and extensive empirical tuning. However, applying this approach has increasingly become difficult due to the vast optimization spaces and configurations in a rapidly moving hardware landscape. Consequently, machine-learning-based approaches has emerged as a promising approach for automatically learning effective compiler optimization decisions from program structure and measured performance. 

Prior work in this area investigated learning-based optimization for LLVM and related intermediate representations using graph neural networks, large language models and reinforcement learning~\cite{PROGRAML, LLMCompiler, CompilerGym}. These approaches demonstrate the potential of replacing or complementing hand-crafted heuristics with learned optimization strategies. Additionally, works such as~\cite{Baghdadi2021DeepCostModel, Chen2018TVM, Adams2019OptimizeHalide} have investigated ML-based optimization prediction for domain-specific languages (DSLs) such as Tiramisu, TVM and Halide. However, much of the existing work considers a particular optimization problem or a single representation level in isolation.

The Multi-Level Intermediate Representation (MLIR)~\cite{MLIR_EndOfMooresLaw} introduces a compounding optimization challenge. MLIR-based compilers progressively transform programs through multiple dialects and abstraction levels, with each level exposing different optimization opportunities and configuration spaces. Decisions made at one stage can alter the program representation and influence the effectiveness of optimizations applied later in the compilation pipeline. This makes compiler auto-tuning in MLIR naturally suitable for a learning approach that can reason about multiple, potentially heterogeneous optimization decisions and their combined effect on application performance. In this paper, we explore this problem through a new formulation, the Multi-Agent Reinforcement Learning for Intermediate Representations (\name{}), a RL framework that formulates compiler autotuning as a cooperative multi-agent reinforcement learning problem for MLIR-based compiler pipelines.

Unlike prior reinforcement-learning work in MLIR~\cite{RLMLIR}, which focuses on a specific optimization problem, we formulate compiler auto-tuning as a cooperative multi-agent reinforcement learning problem. In \name, multiple agents can collaborate within an optimization stage, with different policies handling different classes of optimization decisions. The design can also be extended across sequential stages of the MLIR lowering pipeline, allowing optimization decisions made at one stage to influence those made later. A graph neural network encodes the compiler IR using combined control-flow and data-flow information, providing structural program features to the learning system. During training, individual agents make decisions from local representations of their optimization targets, while a centralized critic uses information from the wider program to evaluate their combined effect. The resulting optimization configuration is applied through the compiler's existing transformation mechanisms, compiled, and executed, with measured execution time used directly to derive the reinforcement-learning reward.

We demonstrate this formulation in the IREE compiler~\cite{IREE} for tile-configuration auto-tuning. The current implementation considers a single optimization stage containing multiple performance-critical operations. Separate policies are used for contraction and convolution operations, and their predicted tile configurations are combined into an IREE Transform-dialect tuning specification. This allows the agents to make operation-specific decisions while learning from the performance of the resulting compiled application as a whole. More specifically we make the following contributions:
\begin{enumerate}[leftmargin=*]
\item \textit{Cooperative multi-agent formulation for MLIR compiler autotuning} -- We formulate compiler autotuning in MLIR-based pipelines as a cooperative multi-agent reinforcement learning problem. The formulation supports heterogeneous optimization decisions within a compiler stage and is designed to extend to sequential optimization stages in multi-level MLIR lowering pipelines.

\item \textit{Graph-based learning with centralized training and decentralized decision making} -- We develop a graph representation that combines control-flow and data-flow information from MLIR and use a shared graph neural network to extract program features. Individual agents make optimization decisions using local program information, while a centralized critic uses a global program representation to guide cooperative learning from a shared runtime reward.

\item \textit{Performance-aware graph representation} -- We develop a GNN-based runtime cost model that combines learned operation-level contributions with a graph-level correction. The cost model is pretrained using measured program runtimes, and its learned graph encoder provides the shared program representation used by the RL policies and centralized critic.

\item \textit{IREE implementation and end-to-end evaluation} -- We instantiate \name{} in IREE for tile-configuration prediction of contraction and convolution operations. The predicted configurations are materialized using IREE's existing Transform-dialect and lowering mechanisms, and the policies are trained using measured execution time. Across AlexNet\cite{alexnet2012}, VGG16\cite{vgg}, and ResNet18\cite{resnet}, \name{} achieves end-to-end speedups of up to $2.05\times$ on CPU and $1.82\times$ on GPU over IREE's default configurations.
\end{enumerate}
To the best of our knowledge, this is the first work to formulate compiler autotuning in MLIR as a cooperative multi-agent reinforcement learning problem. In contrast to existing RL approaches for MLIR, which learn optimization decisions using a single agent, \name~enables multiple specialized agents to make local optimization decisions while learning cooperatively from the measured performance of the resulting executable. A key new feature is the combination of graph-based program representations with centralized training and decentralized optimization decisions under a shared end-to-end runtime reward. The performance evaluation demonstrates, \name{} achieving considerable improvements providing evidence that cooperative learning can discover optimization configurations that improve upon the compiler's existing heuristics.

\begin{figure}[t]
  \centering
  \includegraphics[width=0.75\columnwidth]{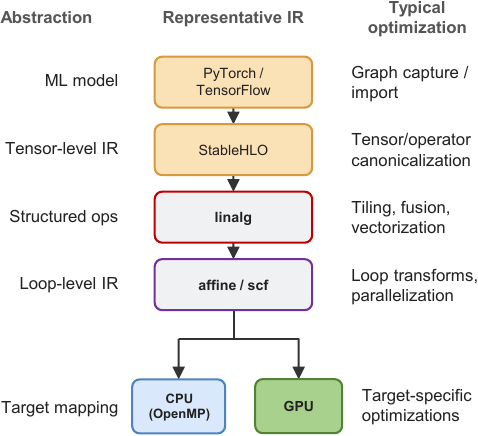}
  \caption{MLIR Lowering Pipeline}
  \label{fig:ml_compiler_pipeline}\vspace{-0.5cm}
\end{figure}

\section{Background}\label{sec:background}
\subsection{MLIR-Based Machine-Learning Compilers}
\noindent Machine-learning compilers translate high-level models into executable code for a wide range of target architectures. Achieving high performance requires transformations at several levels of abstraction, ranging from high-level tensor and linear-algebra operations to loop transformations, vectorization, memory-layout optimization and hardware-specific code generation. The effectiveness of these transformations depends on both the structure of the input program and the characteristics of the target hardware. 

The Multi-Level Intermediate Representation (MLIR)~\cite{MLIR_EndOfMooresLaw} provides a compiler infrastructure in which different levels of abstraction are represented using \emph{dialects}. A dialect defines operations, types, and attributes for a particular domain or abstraction level, while allowing operations from different dialects to coexist within the same intermediate representation albeit at different levels of abstraction. This enables programs to be progressively transformed from high-level representations towards representations suitable for target-specific code generation.

For example, a MLIR lowering pipeline as shown in Figure \ref{fig:ml_compiler_pipeline}, consists of multiple stages, each corresponding to a different dialect level. The \texttt{linalg} dialect represents structured linear-algebra computations such as contractions and convolutions. These operations expose iteration and data-access structure while retaining information that can be exploited by transformations such as tiling, fusion, and vectorization. As compilation progresses, computations can be represented using lower-level dialects such as \texttt{affine} and \texttt{scf}, where loop and control-flow transformations can be performed, and eventually lowered towards target-specific representations.

This multi-level representation provides considerable flexibility, but also introduces a large optimization space. An optimization decision does not only determine whether a transformation is applied; many transformations expose configuration parameters such as tile sizes, loop dimensions, vector widths, and distribution strategies. Furthermore, transformations applied at one point in the lowering process change the IR observed by subsequent compiler stages. Consequently, locally effective decisions are not necessarily optimal when considering the final execution performance of the complete program. This motivates compiler autotuning methods that can reason about multiple, heterogeneous optimization decisions and their combined effect on performance.

\subsection{IREE Code Generation and Tuning}
\noindent Intermediate Representation Execution Environment (IREE)~\cite{IREE} is an MLIR-based compiler and runtime system for deploying machine-learning workloads to CPUs, GPUs, and other accelerators. During compilation, IREE partitions the program into \emph{dispatches}. A dispatch is a region of computation that is treated as a unit for code generation and execution on the target device. It may contain a single tensor operation or several operations that have been fused together by earlier compiler transformations. For example, a matrix multiplication together with surrounding element-wise operations may be represented as one dispatch and compiled as a single executable unit. An input program may therefore be divided into multiple dispatches, each containing a different group of computations. Each dispatch therefore defines a local code-generation problem: IREE must decide how the computations inside it should be tiled, distributed, vectorized, and lowered for the target hardware. Once dispatches have been formed, the operations within each dispatch are progressively lowered from high-level tensor representations towards lower-level loop, vector, and target-specific representations. The code-generation decisions made for a dispatch can have a significant impact on the runtime of that dispatch and, collectively, on the execution time of the complete machine-learning model. 

In IREE, a central mechanism controlling this process is the \emph{lowering configuration} which specifies how the code-generation pipeline transforms operations within a dispatch. These parameters depend on the computation being lowered, such as a contraction or convolution, and on properties of the target hardware. Tiling is particularly important because it determines how an operation's iteration space is decomposed across different levels of the memory and execution hierarchy.


For the CPU backend considered in this work, IREE lowering configurations define tiling parameters at several levels, including \texttt{distribution}, \texttt{cache\_parallel}, \texttt{cache\_reduction}, and vector-level tiling. The corresponding tile dimensions depend on the operation type; for example, matrix multiplication and convolution expose different iteration spaces and therefore different configuration spaces. 
The per-operation action spaces explored by our policies  contain approximately $1.96\times10^{10}$ joint actions for CPU matmuls and $4.1\times10^{7}$ for CPU convolutions, compared with 64,800 and 72,576 configurations for their GPU counterparts, respectively. For ResNet18 on the CPU, the joint configuration space across all tuned operations exceeds $10^{120}$ possible configurations. 

IREE allows these code-generation choices to be supplied externally through MLIR's Transform dialect. A tuning specification matches target operations and attaches the corresponding lowering configuration, which is then applied by IREE's existing code-generation pipeline. This provides a natural interface for autotuning: an external optimizer can generate alternative configurations, compile and execute them, and use the measured runtime to guide the search. Our approach builds on this mechanism, learning configurations for existing IREE transformations rather than introducing new compiler passes.

\subsection{Reinforcement Learning for Compiler Auto-tuning}
\noindent Reinforcement learning (RL) is a learning paradigm in which an agent interacts with an environment, observes its current state, selects an action, and receives a reward based on the outcome. Through repeated interactions, the agent learns a policy that aims to maximize the expected reward. As such, compiler autotuning can be naturally formulated as an RL problem. The compiler intermediate representation provides the program state, an action represents an optimization decision or configuration, and the performance of the resulting compiled program provides the reward signal. This allows optimization strategies to be learned directly from the measured effect of compiler decisions rather than from manually labeled examples.

Multi-agent reinforcement learning (MARL) extends RL to problems involving multiple interacting agents, while \emph{centralized training with decentralized execution} (CTDE) is a commonly used approach for training cooperative agents. These concepts have been applied in a range of multi-agent decision-making problems~\cite{Busoniu2008MARL, Lowe2017MADDPG, Foerster2018COMA}. In this work, we introduce their use as the basis of a cooperative formulation for MLIR compiler auto-tuning, where multiple compiler optimization decisions are learned jointly from their combined effect on program performance.


\subsection{Related Work}\label{subsec/related_work}

\noindent Machine learning has been widely explored for compiler
autotuning and optimization heuristic selection. Learning-based cost models have been used to guide search over large optimization spaces in domain-specific compilers. For example, Tiramisu uses a learned cost model to predict the performance of alternative schedules \cite{Baghdadi2021DeepCostModel}, while TVM applies learned cost models to guide the search for efficient tensor-program implementations \cite{Chen2018TVM}. Similarly, the Halide autoscheduler combines a learned performance model with search over scheduling decisions
\cite{Adams2019OptimizeHalide}. Learning-based approaches have also been investigated for optimization decisions in lower-level compiler IRs, including LLVM \cite{LLMCompiler,Cummins2024MetaLLMCompiler}. Recent work~\cite{MLDrivenHardwareCostModelMLIR} introduced an ML-based cost model for the MLIR \texttt{xpu} dialect targeting Intel GPUs and suggested that it could serve as a reward model for RL-based optimization.
These approaches demonstrate the effectiveness of learning compiler heuristics, but typically use a predictive model to guide a separate search procedure or focus on a particular optimization space.

Program representation is another important aspect of learning-based compiler optimization. Traditional approaches often rely on manually engineered program features, while more recent work has investigated representations that preserve the structural properties of compiler IR. ProGraML \cite{PROGRAML}, for example, represents programs using graphs that capture control, data, and call relationships and applies message-passing graph neural networks to program-analysis and optimization tasks. Such graph representations motivate our use of structural IR information; however, in our work the graph representation is used as
a shared representation for cooperative reinforcement-learning agents rather than as an independent prediction model.

Reinforcement learning has also been explored for compiler
optimization. CompilerGym \cite{CompilerGym} provides standardized environments for applying RL and other search techniques to compiler optimization problems such as LLVM pass ordering. PolyGym \cite{PolyGym} formulates polyhedral loop-transformation search as a Markov decision process. More recently, MLIR RL \cite{RLMLIR} introduced an RL environment for optimizing MLIR \texttt{linalg}  operations and demonstrated a single-agent approach to selecting loop transformations for CPU execution. However, that work optimizes each operation in isolation, whereas our approach optimizes a whole model containing multiple operations. These works establish RL as a viable approach to compiler optimization, but primarily formulate the optimization task around a single agent or a specific optimization
space.

Multi-agent reinforcement learning has previously been applied to compiler optimization in RL4ReAl \cite{VenkataKeerthy23}, which formulates LLVM register allocation using multiple cooperating agents for register-allocation subproblems. Our work differs in both scope and formulation. Rather than decomposing a single conventional compiler optimization such as register allocation, \name{} formulates MLIR compiler autotuning as a cooperative multi-agent problem in which different policies make heterogeneous optimization decisions and learn from their combined effect on the execution performance of the compiled program. To the best of our knowledge, this is the first application of cooperative multi-agent reinforcement learning to autotuning optimization configurations in an MLIR-based compiler.

\begin{figure}[t]
    \centering
    \includegraphics[width=0.44\textwidth]{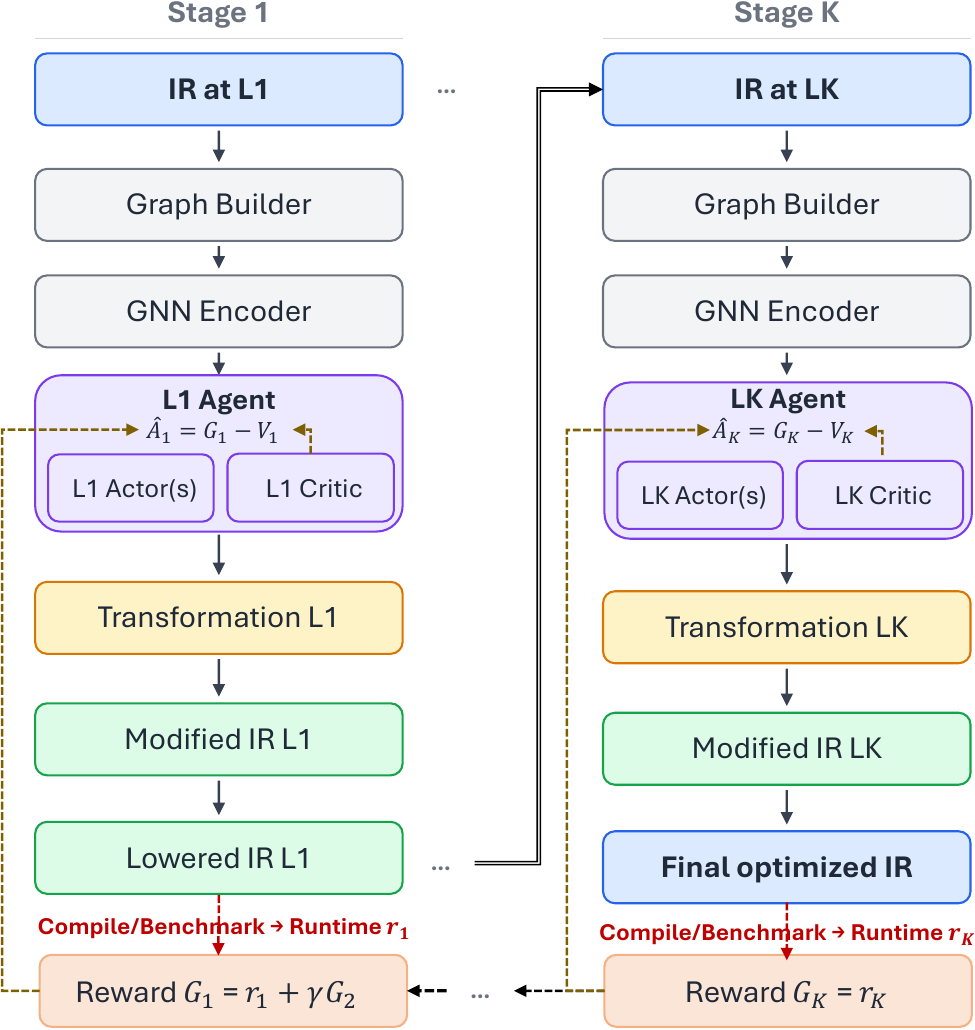}
    \caption{General multi-stage optimization architecture of \name, with sequential optimization stages, runtime-guided rewards and centralized critics.}
    \label{fig:marl_mlir}\vspace{-0.6cm}
\end{figure}

\vspace{-0.4cm}\section{\name}\label{marl_mlir}
\noindent The overall architecture of the \name{} formulation works as follows: Consider a compiler pipeline containing $K$ optimization stages, denoted by $\mathrm{OPT}\text{-}L_1,\ldots,\mathrm{OPT}\text{-}L_K$.
At stage $k$, the current intermediate representation is converted into a graph representation and encoded using a shared graph neural network. One or more optimization policies then use this representation to predict the transformations or configuration parameters associated with that stage. The selected decisions are applied to the compiler IR, producing a modified IR that is subsequently passed to the
next stage. Figure~\ref{fig:marl_mlir} illustrates this general architecture. A stage may contain multiple specialized policies when the optimization problem contains heterogeneous decisions. These policies cooperate towards the common objective of improving the performance of the resulting compiled program. Since an optimization decision at an early stage can alter the IR observed by later stages, \name~retains the sequential dependency between optimization stages rather than treating
each stage as an independent tuning problem.

At each optimization stage, the predicted transformations are applied to the current IR and the resulting program is compiled and benchmarked. The measured execution time is used to derive a stage reward $r_k$, providing direct feedback on the effect of the selected optimization decisions. Since decisions made at an earlier stage may influence the effectiveness of subsequent optimizations, the training signal for stage $k$ also incorporates rewards obtained at later stages. This is captured
using a future-aware return $G_k$, described in
Section~\ref{sequential_multi_agent_rl}.

Each optimization stage follows a centralized-training,
decentralized-execution (CTDE) structure. The actors select optimization decisions from their respective observations, while a centralized critic uses a global representation of the IR at that stage to estimate the expected return. The difference between the observed return $G_k$ and the critic's value estimate is used to compute the advantage for updating
the stage policies. The critic is used only during training. Optimization decisions during inference are made by the actors. The resulting modified IR is then lowered to the representation required by the next optimization stage. Consequently, the output of $\mathrm{OPT}\text{-}L_k$ becomes the input to
$\mathrm{OPT}\text{-}L_{k+1}$, allowing optimization decisions and their effects to propagate through the compiler pipeline.

The architecture in Figure~\ref{fig:marl_mlir} presents the general multi-stage formulation of \name{}, supporting cooperative optimization within and across sequential compiler optimization stages. In the current IREE implementation, we instantiate this formulation using a single code-generation optimization stage for tile configuration. Multiple policies within this stage specialize in different operation classes, while cooperating through a shared runtime-based reward. The following sections describe the graph representation, reinforcement-learning formulation, and its implementation in IREE.

\subsection{Graph-Based IR Representation}
\label{sec:graph-based-ir-representation}
\noindent Compiler intermediate representations contain structural relationships between operations, operands, and produced values that are difficult to capture using a flat textual representation. {\name} therefore represents the IR at each optimization stage as a graph that combines data-flow and control-flow information. 

Let $\mathcal{G} = (\mathcal{V}, \mathcal{E})$ denote the graph constructed from IR at a given level. The node set $\mathcal{V}$ contains both operation nodes and SSA-value nodes. Operation nodes represent compiler operations, while value nodes represent the values consumed and produced by these operations. The edge set $\mathcal{E}$ captures relationships between nodes, including operand/result data dependencies and control or structural dependencies present in the IR. Operand-position information is retained on data-flow edges so that the role of each input to an operation can be distinguished. 

The graph is constructed by traversing the MLIR representation using a dialect-aware graph builder. The implementation supports common MLIR dialects including \texttt{linalg}, \texttt{affine}, \texttt{scf},
\texttt{arith}, \texttt{tensor}, and \texttt{memref}, and can be extended
with visitors for downstream compiler dialects. For the IREE
implementation, additional support is provided for IREE-specific
operations. The resulting fused graph provides a common representation
that can be used across different optimization stages and dialects.
\begin{figure}[t]
\centering
\caption{MatMul Dispatch in \texttt{linalg} Dialect}
\label{fig:matmul_dispatch}
\vspace{3pt}
\hrule
\vspace{4pt}\small
\begin{lstlisting}[
    language=MLIR,
    frame=none,
    aboveskip=0pt,
    belowskip=0pt,
    numbers=none
]
func.func @matmul_dispatch(
  %arg0: tensor<4x8xf32>,
  %arg1: tensor<8x4xf32>) -> tensor<4x4xf32> {
  %cst = arith.constant dense<0.0> : tensor<4x4xf32>
  %0 = linalg.matmul
  ins(%arg0,%arg1:tensor<4x8xf32>,tensor<8x4xf32>)
  outs(%cst : tensor<4x4xf32>)-> tensor<4x4xf32>
  func.return %0 : tensor<4x4xf32> }
\end{lstlisting}\normalsize
\hrule\vspace{-0.3cm}
\end{figure}
\begin{figure}
    \centering
    \includegraphics[width=0.9\linewidth]{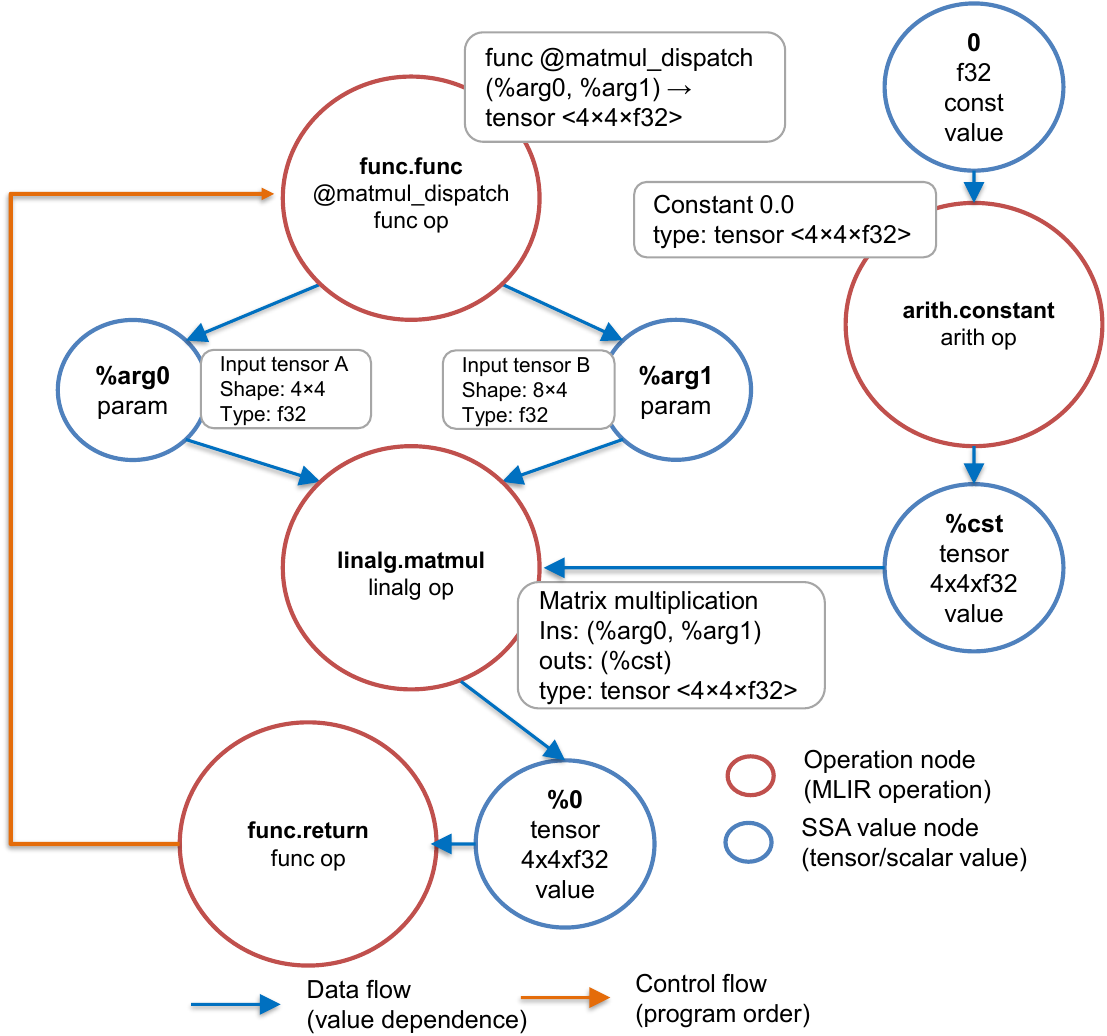}\vspace{-0.2cm}
    \caption{Control and Data flow fused graph for the \texttt{linalg.matmul} example}
    \label{fig:cf_df_graph}\vspace{-0.5cm}
\end{figure}

Figure~\ref{fig:matmul_dispatch} shows a simple \texttt{linalg.matmul} example, while Figure~\ref{fig:cf_df_graph} shows its corresponding graph
representation. Operation nodes and SSA-value nodes are represented
separately, while directed edges preserve the relationships between
operations and their operands and results. This representation enables
the learning model to reason about both the computational structure of
an operation and its surrounding program context.

The graph is subsequently converted into numerical node and edge features. Operation and type information are encoded using the \texttt{all-MiniLM-L6-v2} \cite{reimers2019sentencebert, allminilm} model, while tensor-shape information is incorporated through a learnable shape encoder. These features form the input to the shared graph neural network.

\subsection{Performance-Aware Graph Encoder}
\label{sec:graph_encoder}
\noindent The numerical graph representation is processed by a shared graph neural network (GNN) to obtain a learned embedding of the compiler IR. Through message passing over the graph, the GNN captures structural and contextual information from the operations and their data- and control-flow relationships. The resulting learned representation is subsequently used by the reinforcement-learning policies to make optimization decisions.

Instead of training the graph encoder from scratch solely through the
reinforcement-learning objective, we first pre-train it as a runtime
prediction model. The graph encoder is optimized using supervised regression so that its learned representation captures structural properties of the IR that are relevant to performance. After pre-training, the learned GNN parameters are reused as the shared feature encoder for the reinforcement-learning policies and critic.


\begin{figure}[t]
    \centering
    \begin{minipage}[t]{0.5\columnwidth}
        \centering
        \includegraphics[width=\linewidth]{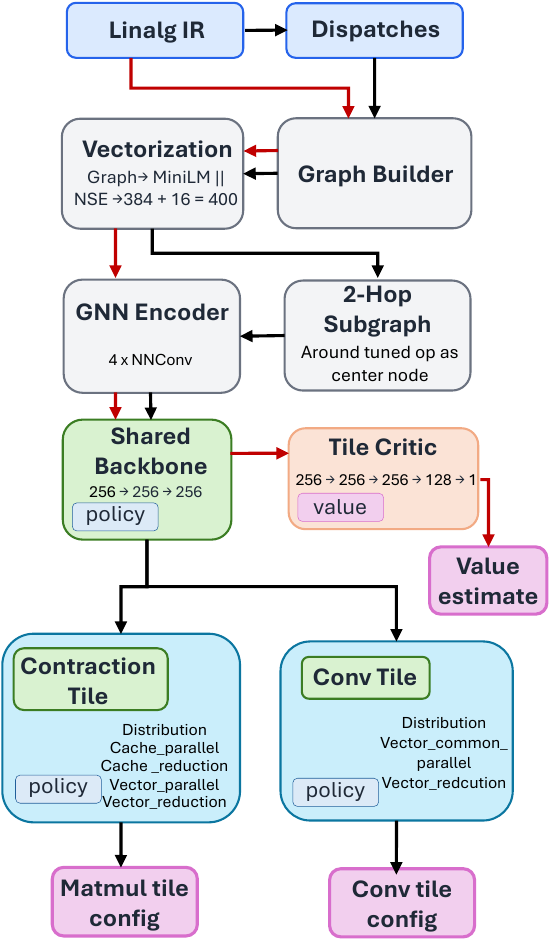}\par
        {\small (a) CTDE RL}
    \end{minipage}%
    \begin{minipage}[t]{0.5\columnwidth}
        \centering
        \includegraphics[width=\linewidth]{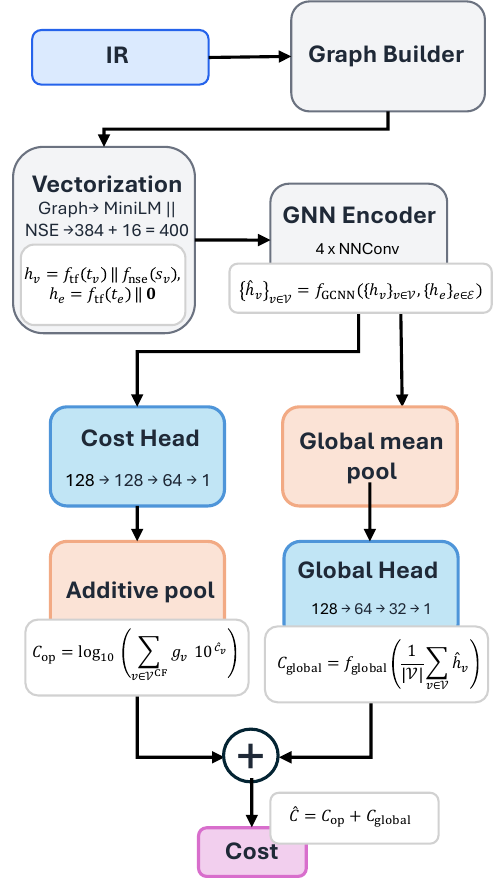}\par
        {\small (b) Cost model}
    \end{minipage}
    \caption{Overview of \name{}: (a) the CTDE reinforcement learning framework and (b) the cost model.}
    \label{fig:ctde}
    \label{fig:feature_extractor}
    \vspace{-0.5cm}
\end{figure}

As noted before, $\mathcal{G}=(\mathcal{V},\mathcal{E})$ denotes the fused control- and data flow graph representation of the current IR. 
Each node $v \in \mathcal{V}$ carries a textual descriptor $t_v$ and a shape descriptor $s_v$, while each edge $e \in \mathcal{E}$ carries a textual descriptor $t_e$. The textual descriptors are converted into numerical representations using the sentence-transformer model
Tensor-shape information is encoded separately using a learnable node-shape encoder $f_{\mathrm{nse}}$. Edge descriptors are encoded with the same transformer model, but since edges carry no shape information, their representations are padded with a zero vector $\mathbf{0}\in\mathbb{R}^{d_s}$ to match the dimensionality of the node features:
\begin{equation}
\resizebox{0.9\columnwidth}{!}{$
h_v = f_{\mathrm{tf}}(t_v)\Vert f_{\mathrm{nse}}(s_v),\ 
\forall v\in\mathcal{V};
\quad
h_e = f_{\mathrm{tf}}(t_e)\Vert\mathbf{0},\ 
\forall e\in\mathcal{E}
$}
\label{eq:node_edge_repr}
\end{equation}
where $\Vert$ denotes vector concatenation. The encoded node and edge features are then processed by a message-passing graph convolution neural network $f_{\mathrm{GCNN}}$. This allows information to be propagated along both the control- and data-flow relationships represented in the graph:
\begin{equation}
    \left\{\hat{h}_v\right\}_{v \in \mathcal{V}}
    =
    f_{\mathrm{GCNN}}\!\left(
        \left\{h_v\right\}_{v \in \mathcal{V}},
        \left\{h_e\right\}_{e \in \mathcal{E}}
    \right),
\end{equation}
where $\hat{h}_v \in \mathbb{R}^{128}$ denotes the contextualized embedding of node $v$. The graph encoder is first trained as a runtime cost model using samples
from \texttt{linalg} operations, \texttt{linalg} IR of whole models, and \texttt{IREE-dispatches} as discussed in section \ref{sec:cost-dataset}. The resulting model represents the structure of \texttt{linalg} level IR and IREE dispatch level IR structures. The
learned encoder is then reused as the shared feature extractor for
the reinforcement-learning policies and critic. Figure~\ref{fig:ctde} shows the overall components of \name{} applied on IREE tile prediction. As described in Section~\ref{sec:graph_encoder}, the cost model is pretrained before RL training. The shared encoder is frozen during RL training: its weights are learned only during cost model pretraining, and RL gradients are not propagated to it.
The runtime prediction model operates over the node embeddings using two
complementary prediction paths. In the first path, two MLP heads map each node to
scalars.
\begin{equation}
    \hat{c}_v = f_{\mathrm{cost}}(\hat{h}_v),
    \qquad
    g_v = \sigma\!\left(f_{\mathrm{gate}}(\hat{h}_v)\right) \in (0,1),
    \enspace \forall\, v \in \mathcal{V},
\end{equation}

\noindent where $\hat{c}_v$ is interpreted as the $\log_{10}$ runtime in
milliseconds of operation $v$ and $g_v$ as how much that node contributes. Only the
control-flow nodes $\mathcal{V}^{\mathrm{CF}} \subseteq \mathcal{V}$ emitted by the
graph builder carry runtime; the remaining nodes represent values, types and
attributes. 
The operation path sums gated per-node runtime estimates, while a second path applies global mean pooling and a \texttt{global\_head} network $f_{\mathrm{global}}$ to capture graph-level information:
\begin{equation}
    C_{\mathrm{op}} = \log_{10}\!\Big(\sum_{v \in \mathcal{V}^{\mathrm{CF}}} g_v\, 10^{\,\hat{c}_v}\Big), 
    C_{\mathrm{global}} = f_{\mathrm{global}}\Big(\frac{1}{|\mathcal{V}|}\sum_{v \in \mathcal{V}} \hat{h}_v\Big).
\label{eq:cost_paths}
\end{equation}
The predicted runtime combines both paths, $\hat{C} = C_{\mathrm{op}} + C_{\mathrm{global}}$. 
In the time domain this is a product rather than a sum,
\begin{equation}
    \hat{T}(\mathcal{G}) = 10^{\hat{C}}
    = \rho(\mathcal{G}) \sum_{v \in \mathcal{V}^{\mathrm{CF}}}
      g_v\, 10^{\,\hat{c}_v},
    \qquad
    \rho(\mathcal{G}) = 10^{\,C_{\mathrm{global}}},
\end{equation}
so the global head acts multiplicatively and captures effects not attributable to
any single operation, such as launch overhead and cache state. Here
$\hat{T}(\mathcal{G})$ is the predicted runtime in milliseconds. Expressing the whole-IR runtime in terms of learned contributions associated with individual operations means that the model does not have to learn the cost of the entire IR as a single monolithic function. Instead, it decomposes the prediction into smaller operation-level contributions, while retaining a graph-level correction for effects that depend on the IR as a whole. This decomposition can help the model learn reusable performance characteristics across different programs and thereby improve generalization to unseen IRs.

Let $T(\mathcal{G}) > 0$ be the measured median runtime in milliseconds. The regression target is
$\tau(\mathcal{G}) = \log_{10} T(\mathcal{G})$, and the model is
trained on a batch $\mathcal{B}$ with the mean absolute error in log space:
\begin{equation}
    \mathcal{L}_{\mathrm{cost}}
    = \frac{1}{|\mathcal{B}|} \sum_{\mathcal{G} \in \mathcal{B}}
      \big|\hat{C}(\mathcal{G}) - \tau(\mathcal{G})\big|
    = \frac{1}{|\mathcal{B}|} \sum_{\mathcal{G} \in \mathcal{B}}
      \Big|\log_{10} \tfrac{\hat{T}(\mathcal{G})}{T(\mathcal{G})}\Big|
\end{equation}
The runtime prediction model is used to obtain a performance-aware graph encoder. Its predicted runtime is not used as the reinforcement-learning reward. During RL training, the optimization decisions generated by the agents are applied to the compiler IR, and the resulting program is compiled and executed. The measured execution time is then used to derive the reward. Thus, the cost-model pre-training provides the learned representation used by the actors and critic, while the reinforcement-learning policies remain guided by measured program performance.

\subsection{Cost-Model Pretraining Dataset}\label{sec:cost-dataset}

\noindent To pre-train the performance-aware graph encoder, we construct a dataset of MLIR graphs paired with measured execution runtimes. Let
$
\mathcal{D}{\mathrm{cost}}
=
\mathcal{D}{\mathrm{op}}
\cup
\mathcal{D}{\mathrm{disp}}
\cup
\mathcal{D}{\mathrm{model}},
$
where $\mathcal{D}{\mathrm{op}}$, $\mathcal{D}{\mathrm{disp}}$, and $\mathcal{D}_{\mathrm{model}}$ contain operation-level, IREE-dispatch-level, and whole-model samples, respectively. Each sample is represented as a pair $\left(\mathcal{G}i,T_i\right) \in \mathcal{D}{\mathrm{cost}},$
where $\mathcal{G}i$ is the fused control- and data-flow graph described in Section~\ref{sec:graph-based-ir-representation}, and $T_i>0$ is the corresponding measured execution runtime. As defined previously, the regression target used during cost-model training is $\tau_i=\log_{10}T_i$.

All runtime measurements used for the dataset were collected on a dual-socket Intel Xeon Gold 6530 system (2 $\times$ 32 cores, 320,MiB L3 cache, four NUMA nodes). 
\noindent \subsubsection{Model corpus}
The whole-model corpus contains 754 models from three sources: 227 from \texttt{torchvision}, 408 from \texttt{timm}, and 119 from HuggingFace \texttt{Transformers} \cite{vaswani2017attention}. To expose the encoder to different computational shapes, vision models are evaluated at batch sizes 1, 4, and 16; text models at batch sizes 1 and 4 with sequence lengths from 64 to 512; and speech models using 1,s and 2,s audio inputs.

\noindent\subsubsection{MLIR generation}
Each model is captured using \texttt{torch.export}, converted to StableHLO using \texttt{torch\_xla}~2.8, and lowered to the \texttt{linalg} dialect through IREE's StableHLO input pipeline. Synthetic operation samples follow the same lowering path, providing a consistent IR representation across operation-, dispatch-, and model-level samples. 

The complete dataset contains 100,796 samples: 47,889 operation-level graphs, 52,153 IREE dispatch graphs, and 754 whole-model graphs. The samples are partitioned into training, validation, and test sets as shown in Table~\ref{tab:dataset-split}. 
\begin{table}[t]
\centering
\caption{Train, validation and test splits of the cost-model dataset.\vspace{-0.2cm}}
\label{tab:dataset-split}
\footnotesize
\setlength{\tabcolsep}{4pt}
\begin{tabular}{@{}lrrrr@{}}
\toprule
\textbf{Split} & \textbf{Operations} & \textbf{Dispatches} & \textbf{Models} & \textbf{Total} \\
\midrule
Train & 32,952 & 36,969 & 370 &  70,291 \\
Val   &  6,680 &  8,451 & 196 &  15,327 \\
Test  &  8,257 &  6,733 & 188 &  15,178 \\
\midrule
Total & 47,889 & 52,153 & 754 & 100,796 \\
\bottomrule
\end{tabular}
\vspace{-0.5cm}
\end{table}

Table~\ref{tab:cost-model-accuracy} reports cost-model accuracy across the three splits. The test split is disjoint from training and validation at every level: no test model, linalg operation, or IREE dispatch appears in either of the other splits. On the test split, the model attains a MAPE of 15.9\% on linalg operations, 32.5\% on IREE dispatches, and 39.9\% on whole models, with 97.1\%, 85.1\%, and 78.7\% of predictions, respectively, falling within $2\times$ of the measured runtime.

Absolute accuracy degrades as granularity coarsens, which is expected: whole-model runtime accumulates scheduling and memory-system effects that no single dispatch graph exposes, and only 188 whole-model samples are available for evaluation. The correlation between predicted and measured runtime nevertheless remains high at every level ($\rho \geq 0.96$ on test), and the median absolute percentage error is substantially below the mean at each level, indicating that the error is concentrated in a small tail rather than spread across the distribution. We therefore do not claim a competitive standalone runtime predictor. The cost model serves a narrower purpose: it supplies the auxiliary regression signal that trains the shared graph encoder (Section~\ref{sec:ctde}), for which the encoder must order IR variants correctly rather than predict their runtimes exactly. The generalization observed on unseen operations and dispatches is sufficient for that role.

\begin{table}[t]
    \centering

\caption{Cost-model accuracy by granularity.
$|\Delta\log|$: mean absolute $\log_{10}$ error;
MdAPE/MAPE: median/mean absolute percentage error;
${\le}2\times$: predictions within $2\times$;
$\rho$: Spearman correlation.\vspace{-0.3cm}}

    \label{tab:cost-model-accuracy}
    \footnotesize
    \setlength{\tabcolsep}{3pt}
    \begin{tabular}{@{}llrccccc@{}}
    \toprule
    Split & Level & $n$ & $|\Delta\log|\!\downarrow$ & MdAPE\,\%$\downarrow$ & MAPE\,\%$\downarrow$ & ${\le}2\times$\,\%$\uparrow$ & $\rho\uparrow$ \\
    \midrule
    \multirow{4}{*}{Train} & Op    & 32{,}952 & 0.073 &  8.8 & 14.9 & 97.0 & 0.991 \\
                           & Disp. & 36{,}969 & 0.101 & 14.1 & 21.0 & 95.9 & 0.992 \\
                           & Model &      370 & 0.068 & 11.4 & 15.9 & 98.6 & 0.995 \\
                           & All   & 70{,}291 & 0.088 & 12.3 & 18.1 & 96.4 & 0.993 \\
    \midrule
    \multirow{4}{*}{Val.}  & Op    &  6{,}680 & 0.097 & 12.9 & 20.6 & 94.7 & 0.986 \\
                           & Disp. &  8{,}451 & 0.137 & 19.0 & 28.7 & 89.6 & 0.988 \\
                           & Model &      196 & 0.128 & 23.1 & 29.4 & 95.9 & 0.983 \\
                           & All   & 15{,}327 & 0.120 & 16.6 & 25.2 & 91.9 & 0.987 \\
    \midrule
    \multirow{4}{*}{Test}  & Op    &  8{,}257 & 0.074 &  9.4 & 15.9 & 97.1 & 0.990 \\
                           & Disp. &  6{,}733 & 0.161 & 24.5 & 32.5 & 85.1 & 0.987 \\
                           & Model &      188 & 0.180 & 32.1 & 39.9 & 78.7 & 0.960 \\
                           & All   & 15{,}178 & 0.114 & 14.6 & 23.6 & 91.5 & 0.989 \\
    \bottomrule
    \end{tabular}
    \vspace{-0.5cm}
\end{table}

\subsection{Sequential Multi-agent RL}
\label{sequential_multi_agent_rl}

\noindent In the general multi-stage formulation illustrated in Figure~\ref{fig:marl_mlir} groups of optimization agents can be assigned to successive stages of the MLIR lowering pipeline, enabling optimization decisions at earlier stages to influence subsequent stages. Since decisions at earlier optimization levels directly influence the IR seen by subsequent levels, the modified IR from level $k$ is passed as input to level $k{+}1$. To capture this cross-level dependency and encourage agents to make decisions that are beneficial not only locally but also for downstream levels, we introduce a future-aware discounted return in Equation \eqref{eq:future_aware_return}.

For a compiler pipeline with $K$ sequential stages, let $r_k$ denote the reward at stage $k$. The future-aware discounted return is:\vspace{-0.2cm}
\begin{equation}
    G_k = \sum_{j=k}^{K} \gamma^{\,j-k}\, r_j
    \label{eq:future_aware_return}
\end{equation}

%
%
\noindent The total loss, aggregated across all $K$ pipeline levels, is:
\begin{equation}
    L_{\name{}} = \sum_{k=1}^{K} \Bigl( L_k^{\mathrm{policy}} + C_v\, L_k^{\mathrm{value}} - C_e\, H_k \Bigr),
    \label{eq:multilevel_loss}
\end{equation}
where $L_k^{\mathrm{policy}}$ is clipped surrogate objective of stage $k$, $L_k^{\mathrm{value}}$ is the corresponding critic loss, and $H_k = \mathcal{H}\!\left(\pi_{\theta_k}(\cdot \mid x_k)\right)$ is the policy entropy used to encourage exploration. $C_v$ and $C_e$ denote the value-loss and entropy coefficients, respectively. The policy and value networks are trained by minimizing $L_{\name{}}$.

\subsection{Centralized Training Decentralized Execution}
\label{sec:ctde}


\noindent A stage may have a single agent or multiple agents, depending on the optimization strategy for that stage. We demonstrate our design on the IREE compiler pipeline. This work explores one optimization stage: per-operation tile configuration prediction. As shown in Figure~\ref{fig:ctde}, operation-level features of the IR are extracted by a shared encoder, and the tile configurations for contraction and convolution operations are then predicted by separate policies. For tile prediction, we follow the MAPPO formulation~\cite{MAPPO} under a centralized training and decentralized execution (CTDE) strategy~\cite{CTDE}: actors with shared parameters act on local observations, while a centralized critic over the whole program supplies the baseline for a shared reward.


\subsubsection{The IREE Tile Prediction Problem Formulation}
At optimization stage $k$, let $\mathcal{N}_k=\{1,\ldots,N_k\}$ denote the set of optimizable operation instances. Each operation $i\in\mathcal{N}_k$ is assigned a role $\psi(i)\in\Psi$ according to its operation class, where $\Psi=\{\texttt{contraction},\texttt{convolution}\}$ in the current IREE implementation. Agents assigned to the same role share policy parameters $\eta_\psi$. Consequently, the number of learned policies is determined by the number of operation classes $|\Psi|$, rather than by the number of operation instances $N_k$.

\subsubsection{Observation Asymmetry}
Let $\mathcal{G}=(\mathcal{V},\mathcal{E})$ be the fused CF and DF graph of the IR at this level, and $\mathcal{G}^i=(\mathcal{V}^i,\mathcal{E}^i)$, the 2-hop neighborhood of $v_i$ in the graph of its dispatch. The shared encoder $g_\theta$ produces node embeddings $H = g_\theta(\mathcal{G}) \in \mathbb{R}^{|\mathcal{V}| \times d}$ with $d=128$. Training is centralized and execution decentralized because the critic and the actors pool different views of $H$:\vspace{-0.2cm}
%
\begin{equation}
    s = \frac{1}{|\mathcal{V}|}\sum_{v \in \mathcal{V}} \hat{h}_v, \qquad
    o^i = \frac{1}{|\mathcal{V}^i|}\sum_{v \in \mathcal{V}^i} \hat{h}_v \,\Big\Vert\, \hat{h}_{v_i}.
    \label{eq:state-obs}
\end{equation}
where $\Vert$ denotes concatenation.
The centralized state $s$ is consumed only by the critic during training. At inference, each agent predicts tiles for its dispatch from $o^i$ alone. 

\subsubsection{Reward}

The joint action is materialized into a transform-dialect tuning specification $\mathcal{T} = \Phi(\{(i, a^i)\}_{i \in \mathcal{N}})$, with which the model is compiled and benchmarked to obtain its runtime $c$. The level reward is the clipped log speedup over the runtime $c^{0}$ of the model compiled with the IREE default configurations, $r = \max(\ln(c^{0}/c),\, r_{\min})$ with $r_{\min} = -3$, and $r = r_{\min}$ if $\mathcal{T}$ is invalid. The specification $\mathcal{T}$ is invalid if compilation fails, if the compiler cannot load $\mathcal{T}$ and silently falls back to its default configurations, if the model fails to run, or if its outputs deviate from those of the default configuration beyond a relative and absolute tolerance of $10^{-3}$. The stage return \(G_k\) is calculated from the sequence of stage rewards using Equation~\eqref{eq:future_aware_return}. In the current single-stage IREE implementation, \(K=1\), and therefore \(G_1=r_1\).

\subsubsection{Centralized Critic and Shared Advantage}
A single critic $V_\omega$ is evaluated once per episode on the centralized state,
producing one advantage that is broadcast to every agent:
\begin{equation}
    A = G - V_\omega(s),
    \qquad
    A^i = A \quad \forall\, i \in \mathcal{N} .
    \label{eq:shared_advantage}
\end{equation}
Equation~\eqref{eq:shared_advantage} is the central design choice. Runtime is observed only for the \emph{fully materialized} specification: the compiler emits one \texttt{transform-config} IR covering all dispatches, instead of per-dispatch reward, whole model runtime measured as reward. Further per-dispatch reward is studied in \ref{sec:ablation-per-op-reward}. The centralized critic supplies the only available baseline, and credit is assigned to individual dispatches implicitly through the policy gradient rather than through separate measurements. Advantages are standardized across the update batch, $\tilde{A} = (A - \mu_A)/(\sigma_A + \varepsilon)$.

\subsubsection{Optimization Objectives}
We train the policies with PPO~\cite{Schulman2017PPO}. For agent $i$ of role $\psi$, the importance ratio factorizes over the $J_\psi$ categorical heads of its policy,
\begin{equation}
    \varrho^i
    = \frac{\pi_{\eta_\psi}(a^i \mid o^i)}{\pi_{\eta_\psi^{\mathrm{old}}}(a^i \mid o^i)}
    = \prod_{j=1}^{J_\psi}
      \frac{\pi^{(j)}_{\eta_\psi}(a^{i,(j)} \mid o^i)}{\pi^{(j)}_{\eta_\psi^{\mathrm{old}}}(a^{i,(j)} \mid o^i)}.
\end{equation}
The policy, value and entropy terms of the tile stage are then
\begin{equation}
\begin{split}
    L^{\mathrm{policy}} &= -\sum_{\psi \in \Psi} \mathbb{E}_{i \in \mathcal{N}^\psi}\big[\min\big(\varrho^i \tilde{A},\, \mathrm{clip}(\varrho^i, 1-\epsilon, 1+\epsilon)\,\tilde{A}\big)\big], \\
    L^{\mathrm{value}}  &= \mathbb{E}\big[(V_\omega(s) - G)^2\big], \qquad
    H = \sum_{\psi \in \Psi} \mathbb{E}\big[\mathcal{H}[\pi_{\eta_\psi}]\big],
\end{split}\vspace{-0.2cm}
\label{eq:tile_level_terms}
\end{equation}
where $L^{\mathrm{value}}$ trains the centralized critic. With a single stage ($K{=}1$), the objective of Equation~\eqref{eq:multilevel_loss} reduces to
\begin{equation}
    L_{\name{}} = \underbrace{L^{\mathrm{policy}} - C_e\, H}_{\phi,\ \eta_\psi} \;+\; \underbrace{C_v\, L^{\mathrm{value}}}_{\omega}.
    \label{eq:training_objective}
\end{equation}
Equation~\eqref{eq:training_objective} is thus the single-level instance of Equation~\eqref{eq:multilevel_loss}. Its two terms share no parameters and are optimized in separate backward passes with independent learning rates. Both actor and critic consume pooled embeddings under a stop-gradient, so the pretrained graph encoder $g_\theta$ receives no gradient from either term. Together, the stop-gradient and the separate updates keep the high-variance policy gradient from destabilizing the critic and the encoder.

\section{Evaluation}
\noindent We evaluate \name~on CPU and GPU targets, first using individual matrix-multiplication kernels to study the learning behaviour in a controlled setting, and then using complete DNN models to evaluate end-to-end optimization. We further analyse the configurations selected for individual operations and compare the proposed shared end-to-end reward with a per-dispatch reward formulation. Unless otherwise stated, speedup is measured relative to the configuration generated by IREE's default optimization heuristics and is defined as $S = T_{\mathrm{IREE}} / T_{\text{\name{}}}$,
where $T_{\mathrm{IREE}}$ and $T_{\name{}}$ denote the measured execution times using the IREE default and \name{}-generated configurations, respectively. Thus, $S>1$ indicates an improvement over IREE. \noindent Table~\ref{tab:test-system} summarizes the evaluation platforms.

\subsubsection{Training setup} The policy and critic networks are trained with PPO~\cite{Schulman2017PPO} using the Adam\cite{adam-optimizer} optimizer with a learning rate of $10^{-4}$. We collect 16 episodes per PPO update and run 4 update epochs, using mini-batches of 4 episodes for the critic and 4 per-operation decisions for the policies, with a clipping range of $\epsilon = 0.2$, an entropy coefficient of $10^{-3}$, and gradient-norm clipping at 0.5. We train for 2000 episodes on the matmul kernels and 4000 episodes on the DNN models.

\subsubsection{Benchmark setting} All runtimes were measured with IREE's \texttt{iree-benchmark-module} tool over three repetitions, and we report the minimum. The same compilation and benchmarking procedure is used for both the IREE baseline and \name{} generated configurations. Policy checkpoints are saved every 100 episodes for the matmul kernels and every 200 episodes for the DNN models. We then ran inference with each checkpoint and recorded the minimum runtime which are reported after convergence, in most cases the final checkpoint.

\begin{table}[t]
\centering\vspace{-0.2cm}
\caption{System specifications.}
\label{tab:test-system}\vspace{-0.3cm}
\footnotesize
\begin{tabular}{lll}
\hline
\textbf{Component} & \textbf{CPU} & \textbf{GPU} \\
\hline
Processor &
2$\times$ AMD EPYC 9334 &
NVIDIA H100 \\

&
@ 3.91 GHz (max.) &
PCIe, 80 GB \\

Architecture &
x86-64 &
Hopper \\

Compute &
2$\times$32 cores, 128 threads &
1$\times$ H100 GPU \\

Memory &
64 MiB L2, 256 MiB L3 &
80 GB device memory \\
Software & 
IREE \texttt{d37fa5a}\footnote{\texttt{d37fa5a838db382c4138e9612616cb0ac4ef448a}}, LLVM 24.0.0 & 
CUDA 12.5\\
\hline
\end{tabular}\vspace{-0.5cm}
\end{table}

\begin{figure}[t]
    \centering
    \begin{minipage}[t]{0.49\textwidth}
        \centering
        \includegraphics[width=\linewidth]{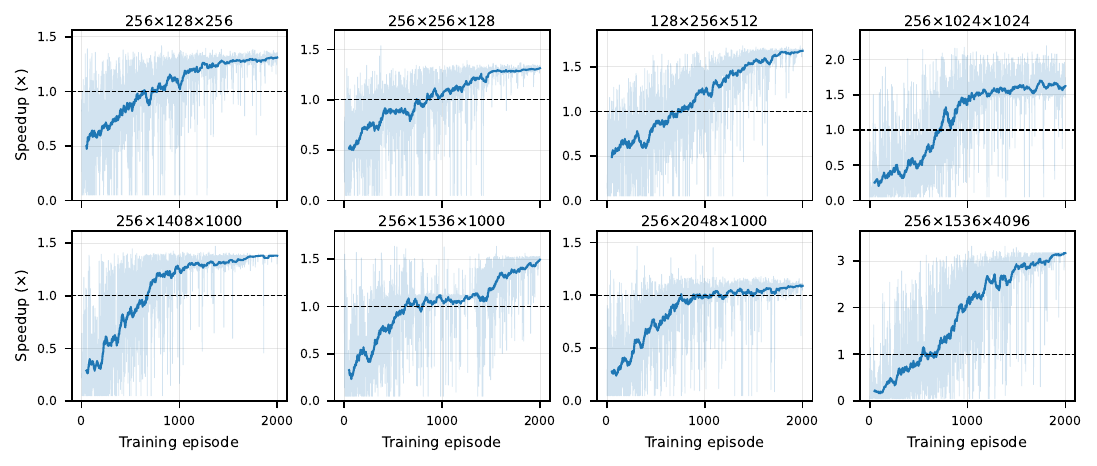}
        \small (a) Speedup over training iterations on CPU
    \end{minipage}
    \hfill
    \begin{minipage}[t]{0.49\textwidth}
        \centering
        \includegraphics[width=\linewidth]{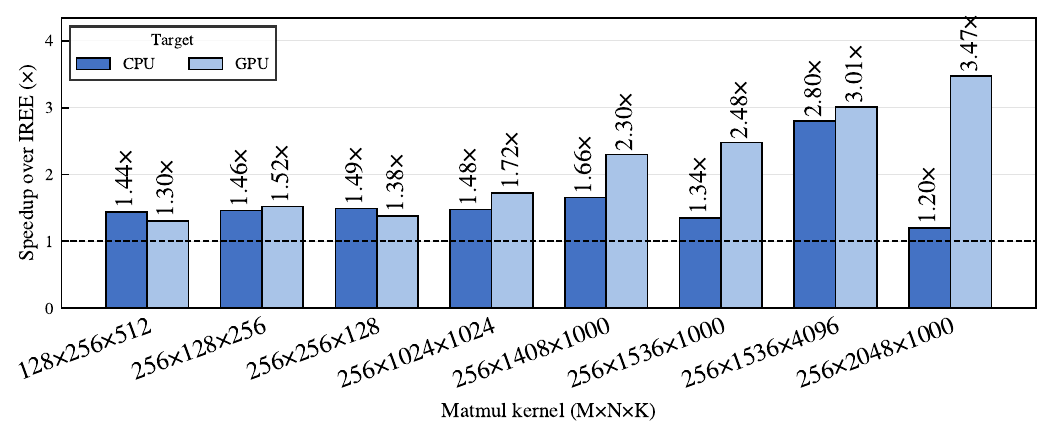}
        \small (b) Speedup per kernel on CPU and GPU
    \end{minipage}
    \vspace{-0.3cm}

\begin{minipage}[t]{0.46\textwidth}
    \vspace{0pt}
    \centering
    \includegraphics[width=\linewidth]{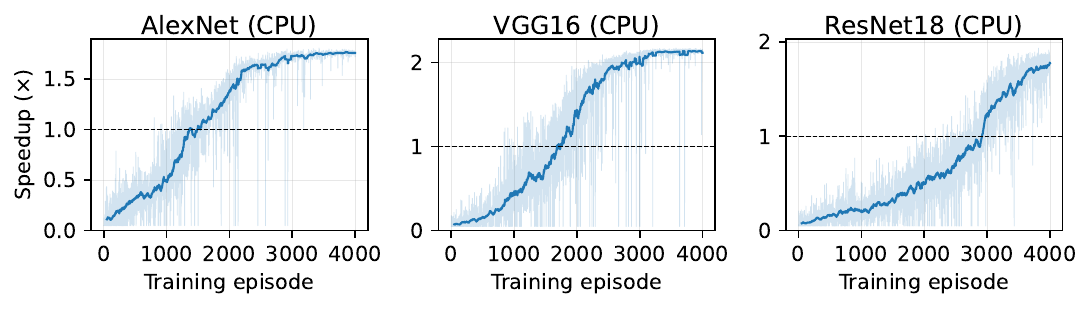}\par
    \includegraphics[width=\linewidth]{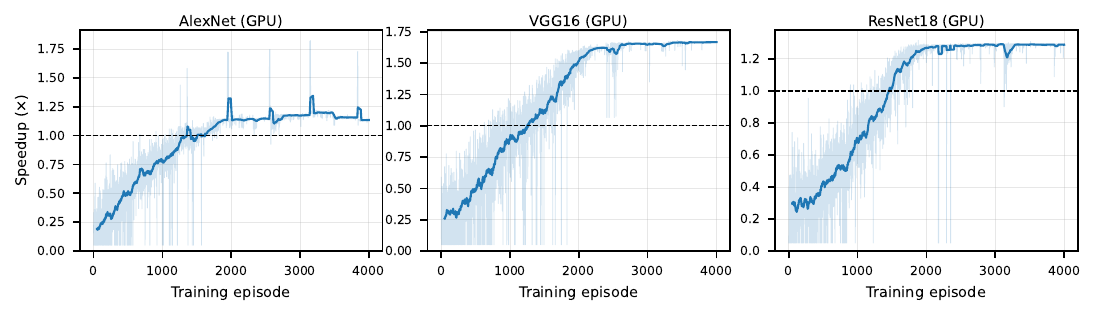}\par
    {\small (c) Speedup over training iteration on CPU and GPU for DNNs}

    \begin{minipage}[t]{0.49\linewidth}
        \vspace{0pt}
        \centering
        \includegraphics[width=\linewidth]{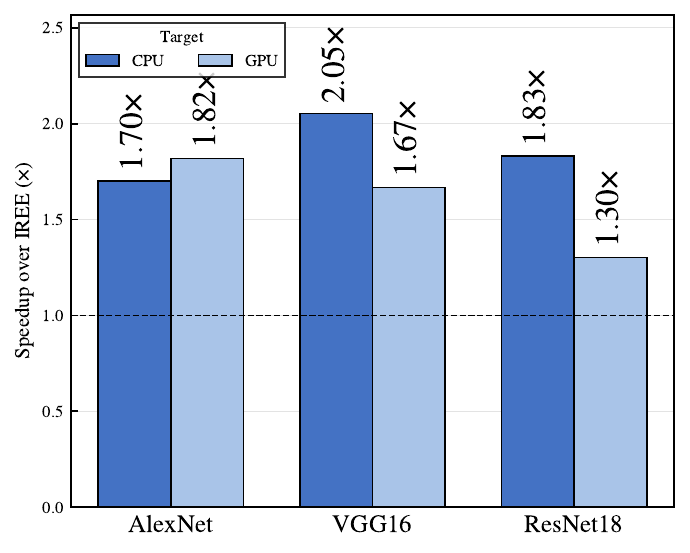}\par
        \vspace{2pt}
        {\small (d) Speedup of \name{} over IREE on CPU and GPU}
    \end{minipage}%
    \hfill
    \begin{minipage}[t]{0.49\linewidth}
        \vspace{0pt}
        \centering
        \includegraphics[width=\linewidth]{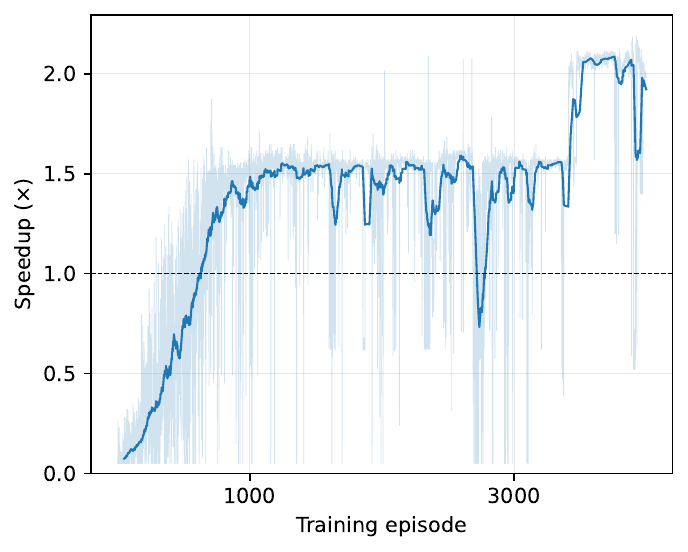}\par
        \vspace{2pt}
        {\small (e) Per-operation reward training of ResNet18 on CPU}
    \end{minipage}
\end{minipage}
\caption{Speed up relative to IREE's default configurations}
\label{fig:speedup}
\vspace{-0.4cm}
\end{figure}

\subsection{Matrix-Multiplication Kernels}
\noindent Figure~\ref{fig:speedup}(a) shows the speedup over the IREE default configuration during training for eight matrix-multiplication kernels on the CPU. During the initial episodes, the policy explores a broad range of tile configurations, many of which perform worse than the IREE baseline. As training progresses, higher-reward configurations are selected more frequently and the measured performance improves. All eight kernels exceed the $1\times$ IREE baseline within approximately the first 500--1000 episodes and subsequently approach a relatively stable performance region. For the $256{\times}1536{\times}1000$ kernel, performance is still improving near the end of the 2000-episode training budget, indicating that additional training may expose further improvements.

Figure~\ref{fig:speedup}(b) compares the best observed checkpoint for each kernel with the corresponding IREE default configuration. On the CPU, \name~achieves speedups ranging from $1.20\times$ to $2.80\times$, while on the GPU the observed speedups range from $1.30\times$ to $3.47\times$. The largest CPU improvement, $2.80\times$, is observed for $256{\times}1536{\times}4096$, the kernel with the longest reduction dimension. The GPU improvement generally increases for the larger kernels: the three smallest kernels achieve $1.30\times$--$1.52\times$, whereas the larger kernels, beginning with $256{\times}1408{\times}1000$, achieve $2.30\times$--$3.47\times$. 

These results demonstrate that the RL policy is able to discover tile configurations that substantially outperform IREE's default configuration across matrix-multiplication problems with different dimensions and on both target architectures.\vspace{-0.0cm}

\subsection{DNN Models}
\noindent We next evaluate whether the optimization can be applied jointly to the multiple dispatches forming complete DNN models. 
Figure~\ref{fig:speedup}(c) shows the end-to-end speedup over IREE during training for AlexNet, VGG16, and ResNet18 on CPU and GPU, respectively. 

As with the individual matrix-multiplication kernels, early episodes contain configurations that perform below the IREE baseline as the policy explores the action space. Performance subsequently improves with training. On the CPU, the AlexNet and VGG16 curves largely stabilize after approximately 2500 and 3000 episodes, respectively. ResNet18 continues to improve near the end of the 4000-episode training budget. On the GPU, the performance of all three models largely stabilizes within approximately 2500 episodes. Figure~\ref{fig:speedup}(d) summarizes the performance of the selected checkpoints. On the CPU, \name{} achieves speedups of $1.70\times$, $2.05\times$, and $1.83\times$ for AlexNet, VGG16, and ResNet18, respectively. On the GPU, the corresponding speedups are $1.82\times$, $1.67\times$, and $1.30\times$.

Unlike the individual-kernel experiment, these measurements capture the combined effect of the configurations selected for multiple dispatches within a complete model. The results therefore show that \name{} can optimize multiple operation instances jointly and obtain end-to-end improvements over the configurations produced by IREE's default heuristics.

\subsection{Per-Dispatch Analysis}
\label{sec:per-op-analysis}

\noindent To understand where these gains come from, we examine the configurations that \name{} predicts for the individual dispatches of ResNet18 on the CPU. Table~\ref{tab:resnet18-cpu-dispatches} reports the predicted tile configurations together with the speedup of each dispatch relative to its IREE default configuration when benchmarked in isolation.

The predicted configurations vary with the shape of each operation. 
As shown in Table~\ref{tab:resnet18-cpu-dispatches}, the policy learns a shape-aware tiling strategy: early layers with large spatial extents are split into small spatial patches, while deeper layers, with fewer spatial positions and more channels, keep the whole spatial plane per workgroup and are parallelized across output channels. The output-channel tile stays aligned with the SIMD width throughout. Every group of dispatches with identical shapes (3/4/6, 10--12, 16--18 and 22--24) receives a single, identical configuration. This shows that the predicted configuration is determined by the features of the operation rather than by its position in the program.

These operation-specific configurations improve most convolutions by $1.27\times$ to $1.52\times$. The first convolution in dispatch-1 improves by $1.18\times$. The gains are negligible for two of the four stride-2 convolutions (dispatches 8 and 20, $1.03\times$ and $1.00\times$), and for the final fully connected matmul (dispatch 27, $1.01\times$), which reflects no improvement and variation is mostly due to runtime noise, hence still room for improvement. Overall, the call-weighted runtime of the tuned dispatches improves by $1.33\times$. Including the untuned dispatches, such as transposes, copies, and element-wise and reduction operations, which \name{} does not modify, the total dispatch runtime improves by $1.21\times$. In isolation, the sum of dispatches improve by $1.21\times$, while the end-to-end speedup for the same checkpoint is $1.83\times$. This difference may arise because isolated dispatch benchmarks do not capture effects that arise only when the full model runs, such as cache reuse between consecutive dispatches, workgroup scheduling and synchronization overhead.

Because the policy maps operation features to configurations rather than memorizing a configuration for each position in a specific program, these results suggest that a single policy could generalize beyond the model it was trained on. Such a policy would remove the need to train a separate policy for each model. Developing a model-agnostic policy is a direction for future work.

\begin{table}[t]
\centering
\vspace{-0.4cm}
\caption{Predicted ResNet18 CPU dispatch tiles (ep4000,
batch 2). Shapes: $H^2{\times}C$ (output),
$K^2{\times}C_{in}$ (kernel);
$^\dagger$ denotes stride-2 convolutions.\vspace{-0.2cm}}
\label{tab:resnet18-cpu-dispatches}
\footnotesize
\setlength{\tabcolsep}{3pt}
\resizebox{\columnwidth}{!}{%
\begin{tabular}{@{}llcccc@{}}
\toprule
\multirow{2}{*}{\textbf{IDs}} & \multirow{2}{*}{\textbf{Output / Kernel}} & \multicolumn{3}{c}{\textbf{Predicted tiles}} & \multirow{2}{*}{\textbf{Speedup}} \\
\cmidrule(lr){3-5}
 & & Dist. & Vec.\ par. & Vec.\ red. & \\
\midrule
1              & $112^2{\times}64$ / $7^2{\times}3^\dagger$ & [64,4,8,16]   & [1,1,8,64] & [1,32,16] & 1.18$\times$ \\
3, 4, 6        & $56^2{\times}64$ / $3^2{\times}64$         & [64,2,8,16]   & [1,1,8,64] & [1,32,4]  & 1.38--1.47$\times$ \\
8              & $28^2{\times}128$ / $3^2{\times}64^\dagger$ & [1,4,128,16]  & [1,1,0,8]  & [1,1,16]  & 1.03$\times$ \\
10--12         & $28^2{\times}128$ / $3^2{\times}128$       & [4,1,128,16]  & [1,1,0,32] & [1,1,8]   & 1.34--1.52$\times$ \\
14             & $14^2{\times}256$ / $3^2{\times}128^\dagger$ & [4,1,32,16]   & [1,1,0,32] & [1,1,16]  & 1.46$\times$ \\
16--18         & $14^2{\times}256$ / $3^2{\times}256$       & [1,32,32,16]  & [1,1,0,32] & [1,1,16]  & 1.27--1.47$\times$ \\
20             & $7^2{\times}512$ / $3^2{\times}256^\dagger$ & [0,32,256,16] & [1,1,0,64] & [1,1,4]   & 1.00$\times$ \\
22--24         & $7^2{\times}512$ / $3^2{\times}512$        & [0,0,256,16]  & [1,1,0,64] & [1,32,4]  & 1.26--1.48$\times$ \\
\midrule
27 (matmul)    & $1000$ / $K{=}512$                         & [32,4]        & [1,8]      & [8]       & 1.01$\times$ \\
\midrule
\multicolumn{5}{@{}l}{Tuned dispatches (call-weighted total)} & 1.33$\times$ \\
\multicolumn{5}{@{}l}{All dispatches (incl.\ untuned)}        & 1.21$\times$ \\
\bottomrule
\end{tabular}%
}\vspace{-0.6cm}
\end{table}

\vspace{-0.0cm}\subsection{Ablation: Per-Dispatch Reward}
\label{sec:ablation-per-op-reward}
\noindent \noindent The proposed CTDE formulation uses a shared reward derived from the end-to-end runtime of the complete model. To examine the effect of this reward formulation, we compare it with an alternative in which each tuned dispatch receives a reward derived from its own isolated runtime. Each dispatch $m$ is benchmarked in isolation, and every agent $i$ is rewarded with the clipped log speedup of its own dispatch $m(i)$ over the IREE default configuration: 
$
r^i = \max(\ln(c^{0}_{m(i)} / c_{m(i)}),\, r_{\min}),
$
where $c^{0}_{m}$ and $c_{m}$ are the runtimes of dispatch $m$ under the default and the predicted configurations. Since each agent now receives its own reward, the centralized critic $V_\omega(s)$ is replaced by a critic $V_\omega(o^i)$ that estimates the value of each operation from its local observation, and the shared advantage of Equation~\eqref{eq:shared_advantage} becomes a per-operation advantage, $A^i = r^i - V_\omega(o^i)$.

Figure~\ref{fig:speedup}(e), shows the resulting training behaviour for ResNet18 on the CPU. The agents converge in fewer episodes with the per-dispatch reward than with the CTDE formulation, because each agent receives a direct credit signal for its own action rather than a shared, noisier model-level signal. The per-dispatch reward also achieves a higher final speedup over the IREE baseline on ResNet18 ($2.03\times$ versus $1.83\times$ for CTDE), a further $10.9\%$ improvement. However, this comes at a substantially higher tuning cost. The per-dispatch formulation requires 33.13 hours of training, compared with 7.44 hours for CTDE for ResNet18 on CPU targets. Thus, CTDE reduces training time by $77.5\%$ while still achieving a substantial $1.83\times$ speedup over IREE. This trade-off arises because the per-dispatch formulation requires separate compilation and benchmarking of individual dispatches, whereas CTDE uses a single end-to-end benchamrk to evaluate the joint configuration. The result demonstrates that CTDE offers a more computationally efficient tuning strategy, albeit with a lower final speedup in this experiment. The per-dispatch approach could become more practical and attractive if, in future, the pretrained cost model were used to estimate dispatch rewards, avoiding the need to compile and benchmark every dispatch individually.\vspace{-0.3cm}


\section{Conclusion}
\noindent This paper presented \name{}, a cooperative MARL framework for optimization in MLIR-based compilers, evaluated on tile-configuration prediction in the IREE compiler pipeline. \name{} combines a graph-based representation of MLIR with a performance-aware encoder pretrained using a runtime cost model. For matrix-multiplication kernels, \name{} achieved speedups of $1.20\times$--$2.80\times$ on CPU and $1.30\times$--$3.47\times$ on GPU over IREE's default heuristics. For the evaluated DNN models, it achieved end-to-end speedups of $1.70\times$--$2.05\times$ on CPU and $1.30\times$--$1.82\times$ on GPU. In contrast to prior work focused on tuning individual operations, \name{} optimizes complete models end to end, navigating the resulting large configuration space and identifying high-performing configurations within relatively few episodes. We also introduced a reward formulation for cooperative multi-stage RL, which we plan to evaluate in future work. The framework is implemented as a reusable library for developing RL-based auto-tuners for MLIR compilers, with the full implementation planned for open-source release.


In this work, we evaluated \name{} on a single optimization stage. Future work will extend the framework to additional stages of the IREE optimization pipeline, enabling the multi-stage formulation to be evaluated across different levels of the compiler. In addition, the per-operation analysis in Section~\ref{sec:per-op-analysis} shows that the learned policy selects different tile configurations according to operation features. Building on this observation, we will investigate model-agnostic policies that can transfer optimization decisions to unseen DNN models. Finally, we will extend the current cost model (Section~\ref{sec:graph_encoder}) to capture the performance impact of tile configurations and investigate its use as a surrogate reward, reducing reliance on costly and noisy runtime measurements.


\appendices

\FloatBarrier

\bibliographystyle{IEEEtran}
\bibliography{IEEE/biblography}
\end{document}